\documentclass[11pt]{article}
\usepackage[a4paper,margin=1in]{geometry}
\usepackage{amsmath,amssymb}
\usepackage[colorlinks=true,allcolors=blue]{hyperref}
\usepackage{booktabs}
\usepackage{longtable}
\usepackage{authblk}
\usepackage{graphicx}
\usepackage{microtype}

\title{\bfseries The Epistemological Ladder: descent for scale,\\ ascent for understanding in AI-enabled biomedical research}

\author[1]{Ernesto Damiani\thanks{Corresponding author: ernesto.damiani@unimi.it}}
\author[2]{Maria P. Abbracchio}
\affil[1]{Department of Computer Science, University of Milan, Milan, Italy}
\affil[2]{Department of Pharmacological and Biomolecular Sciences, University of Milan, Milan, Italy}
\date{}

\begin{document}
\maketitle

\begin{abstract}
\noindent Large language models are rapidly entering biomedical research ahead of established evaluative standards. We show that life-science inference is stratified by epistemic value and formalize this as a three-rung Epistemological Ladder: theory-driven reasoning, interpretable machine learning, and opaque foundation models. Moving down the ladder for scale is often necessary; preserving scientific rigor requires retaining the instruments to climb back up. We define seven criteria for epistemic ascent and apply them to a published re-analysis of the terminated AMARANTH trial alongside a calibrated synthetic trial simulation. Both studies achieve only partial ascent and fail in complementary ways: simulation provides calibration unavailable in single trials, while clinical re-analysis supplies real-world cohort provenance. Finally, we propose concrete governance updates to reporting guidelines, emphasizing that declaring where machine inference stops is essential for trustworthy AI-assisted clinical science.
\end{abstract}


\section{Introduction}

Artificial intelligence is being absorbed into biomedical research at speed. On some
benchmarks, these systems outperform domain experts — on BrainBench, 81.4\% accuracy in
predicting neuroscience results against 63.4\% for experienced
researchers~\cite{luo2025} — while raising documented concerns about bias, provenance,
and the erosion of human insight. A survey of knowledge workers found that higher trust in
an AI tool predicted \emph{less} reported critical thinking, not more~\cite{lee2025}, and
Messeri and Crockett have argued that such tools produce \emph{illusions of
understanding}: communities believe they comprehend more than they do because a machine
has covered ground they no longer walk themselves~\cite{messeri2024}.

Our concern is narrower but deeper. It is not that machine inference is untrustworthy.
It is that machine inference of different kinds carries different \emph{epistemic
value}, that biomedical research is migrating from higher-value to lower-value forms,
and that the migration is invisible because nothing in current practice requires anyone
to declare which kind of inference a claim rests on.

We propose making epistemic value visible. The \emph{Epistemological Ladder} is a
three-rung scale for the inferences supporting a biomedical claim, with conditions under
which a claim may be said to have moved up it. We apply it twice — to a published
re-analysis by another group, and to a simulation of our own — and in both cases, it
locates a claim lower than its natural summary suggests.

\section{Three rungs}

\begin{figure}[t]
\centering
\includegraphics[width=0.4\textwidth]{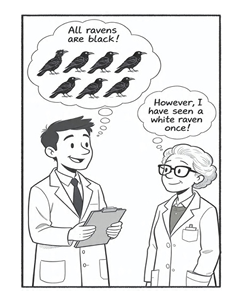}
\caption{Popperian falsification}
\label{fig:popper}
\end{figure}

Scientific knowledge is provisional. For a claim to count as scientific, it must be
possible to conceive of an observation that would prove it wrong; falsifiability, in this
sense, is what distinguishes empirical science~\cite{popper1963}. The textbook illustration is that ``all ravens are black'' is refuted not by a thousand black ravens
but by one white one (Fig.~\ref{fig:popper}).

In the original Popperian view, a single white raven is decisive, which avoids the problem
of induction by enumeration. Practice in the life sciences follows a weaker and more
realistic notion: \emph{inference to the best explanation}
(IBE)~\cite{harman1965,lipton2004}. The anomalous observation generates two competing
accounts that the bird was misidentified or that the generalization is false — and
the scientist adopts whichever explanation accounts for the whole record better.
A single anomaly is not automatically fatal, and theories are displaced by
accumulation rather than by a single refutation.

\subsection*{Top rung: theory-driven, falsifiable inference}

To focus our discussion, we consider the Amyloid Cascade Hypothesis (ACH), which has
structured Alzheimer's disease research for three decades in IBE
form~\cite{hardy1992,selkoe2001}. Post-mortem and genetic observations support a theory
in which amyloid-$\beta$ accumulation is the initiating event; the theory predicts that
reducing A$\beta$ should interrupt the cascade; and that prediction is "risky" in Popper's
sense~\cite{popper1963,thornton2023} because it can fail. Substantial target engagement
without clinical benefit falsifies it. Much of the anti-amyloid trial record — BACE
inhibitors and $\gamma$-secretase inhibitors in particular — constitutes precisely
such a failure. ACH was not refuted by one negative trial but was progressively
\emph{ablated}, as competing accounts (tau-first, vascular, inflammatory,
and multi-factorial) came to explain more of the experimental record~\cite{borgman2015}.
What places such reasoning on the top rung is therefore not deductive purity, nor sensitivity to single counterexamples, but that its claims specify what evidence would count against them and remain answerable to the evidence as a whole.

\subsection*{Middle rung: interpretable machine learning}

The middle rung corresponds to AI models operating on engineered features whose contributions can be assessed. In the AMARANTH trial,
conventional aggregate analysis correctly identified no overall benefit but could not
explain \emph{why}~\cite{wessels2020}, a characteristic limitation of the middle-rung. Models at this rung can be interrogated and carry provenance. Falsifiable \emph{surrogates} can be built: for instance, Shapley analysis can generate symbolic assertions about feature relevance~\cite{hakizimana2025nomological},
and functional-learning procedures such as Marginal Functions Ensemble
(MFE)~\cite{apolloni2020} can produce a symbolic link between feature values and model
output. Rudin has argued that for high-stakes decisions, one should build inherently
interpretable models rather than explain opaque ones after the fact~\cite{rudin2019}; we
take this seriously below because it bears on whether post-hoc methods can support an
ascent at all.

\subsection*{Bottom rung: black-box inference}

LLMs occupy a distinct, lower rung, and the distinction is qualitative rather than one of
degree. In a conventional ML model, a feature's weight bears a fixed relation to its input;
in a transformer, a feature's internal representation is a context-dependent weighted sum
over all other inputs, so its ``importance'' has no stable value to
recover~\cite{elhage2021}. An LLM can produce a plausible conclusion (e.g., lanabecestat
showed no significant efficacy in AMARANTH) with no recoverable path from evidence to
claim. This is what Humphreys named \emph{epistemic opacity}~\cite{humphreys2009}, refined
by Creel~\cite{creel2020} and Sullivan~\cite{sullivan2022}: the problem is not that we
cannot see the weights, but that seeing them would not constitute understanding.

The surrogate methods serving the middle rung do not transfer. Exact Shapley estimation
scales exponentially with the number of features, and an LLM input is a token sequence in a
high-dimensional embedding space; sampling approximations exist~\cite{horovicz2024}, but
regression-based ones are unstable. MFE presupposes a stable oracle whose behavior can be
granulated, which sits awkwardly with the sensitivity of LLM outputs to minor
perturbations~\cite{apolloni2020}. We take these limits seriously rather than promising
that our own technique generalizes: the bottom rung is not merely lower; it is differently
constituted.

\begin{figure}[t]
\centering
\includegraphics[width=\textwidth]{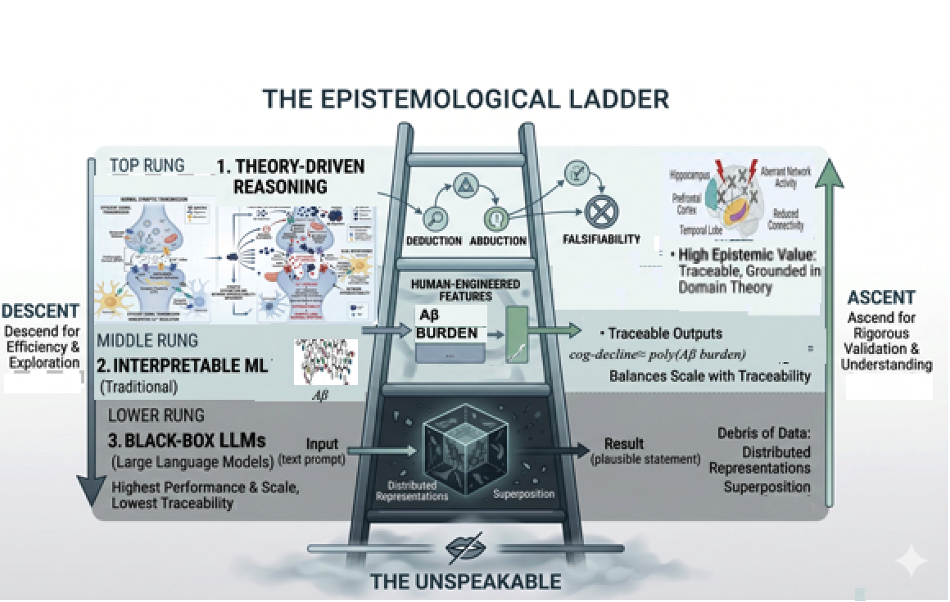}
\caption{The Epistemological Ladder: descent for scale and efficiency, ascent for
verification and understanding. Beneath the bottom rung lies the unspeakable --- the
latent representations that carry no propositional content until a researcher translates
them into a falsifiable surrogate.}
\label{fig:ladder}
\end{figure}

Following Wittgenstein's injunction that ``whereof one cannot speak, thereof one must be
silent''~\cite{wittgenstein1922}, we treat these latent representations as lying outside
propositional language, as the \emph{unspeakable} beneath the ladder
(Fig.~\ref{fig:ladder}). An LLM inference acquires the status of a scientific
contribution only once a researcher \emph{speaks} it: translates it into a symbolic,
falsifiable surrogate open to public critique. That translation is what we mean by
ascent.

\subsection*{Descent and ascent}

Moving down the ladder for scale or cost is frequently the
right decision; some problems are too large for the upper rungs. The peril is not descent
but the loss of the means to climb back: building instruments, institutions, and habits
that live on the bottom rung and mistake it for the summit. An \emph{ascent} is any
procedure that converts a lower-rung output into a claim carrying the epistemic properties
of a higher rung: above all, it can be refuted by evidence.

\section{A worked ascent: AI-guided re-stratification of AMARANTH}

The work by Vaghari and colleagues provides a published, peer-reviewed instance of a
descent--ascent cycle on real trial data~\cite{vaghari2025}.

\paragraph{The descent.} A Predictive Prognostic Model was built using Generalized Metric
Learning Vector Quantization (GMLVQ), trained on ADNI ($n=256$) using medial temporal lobe
gray-matter density from MRI, $\beta$-amyloid from florbetapir PET, and APOE4 status. It
reached 91.1\% accuracy (AUC 0.94) in cross-validation and was confirmed on an independent
ADNI test set ($n=419$). The deployed object is an \emph{ensemble of 400 models}, of which
the top 20\% vote.

\paragraph{The ascent.} Three results convert an opaque ensemble into a middle-rung surrogate. First, the GMLVQ metric tensor is not merely predictive: its diagonal
identifies which features drive classification, and its off-diagonal terms expose
interactions, so the model can be queried  rather than explained after the
fact (Rudin's preferred route~\cite{rudin2019}). Second, the output is used to build a
scalar prognostic index with an external anchor, differing significantly across CN, MCI,
and AD diagnoses (Kruskal--Wallis $\chi^2=121.46$, $p<0.001$). Third, applied
out-of-sample to AMARANTH ($n=1{,}354$) it generated a \emph{risky prediction}: among
slow-progressive patients, lanabecestat 50\,mg was associated with 46\% slowing of decline
on CDR-SOB (Welch's $t(84.76)=2.45$, $p=0.016$; Cohen's $d=0.51$), while rapid progressors
showed none ($t(153.96)=-0.26$, $p=0.80$). From this, the authors derive a prospective
design—82 patients per arm for 90\% power against 762 unstratified—a commitment a future trial can refute.

\paragraph{Where the ascent stops.} Applying our framework's conditions (Table~\ref{tab:compare}) locates the claim precisely, and the location is \emph{middle rung}. Four issues bind it.
(i) \textbf{Endpoint discordance}: the effect appears on CDR-SOB but not on ADAS-Cog13 ($p=0.37$). A disease-modifying effect should not be instrument-dependent.
(ii) \textbf{Attrition}: the headline comparison rests on far fewer patients than the cohort size suggests. In the slow-progressive stratum, the CDR-SOB samples fall from 160 to 138 to 41 (50\,mg) and 142 to 120 to 47 (placebo) across weeks 1, 52, and 104 (Supplementary Table S3A of ref. \cite{vaghari2025}); the
reported degrees of freedom confirm a week-104 contrast on roughly 88 patients. A trial halted for futility is exactly where differential dropout is most likely, and the
1{,}354 figure should not stand in for the analyzed sample. (iii) \textbf{No interaction test}: the argument is carried by a significant result in one stratum and a null in
another, and the difference between significant and non-significant is not itself
significant~\cite{gelmanstern2006}. (iv) \textbf{Mechanistic inversion}: rapid progressors showed \emph{greater} amyloid reduction (21.91\% vs 17.14\%) and \emph{no}
cognitive benefit. This is a highly interesting result of the paper and the one that most clearly prevents climbing to the top rung because it does not sit comfortably within a
linear amyloid cascade; the authors acknowledge that their model cannot explain why. Nor was the finding replicated in the sister trial DAYBREAK-ALZ, which our external-validation condition would require.

None of the above remarks criticize the work, which is careful and explicit about all these points. They demonstrate what the ladder is for. Without it, the natural summary is ``AI rescued a
failed Alzheimer's trial.'' With it, an opaque ensemble was upgraded to a falsifiable surrogate. In turn, the surrogate generated a refutable stratified design worth running, based on evidence from roughly 88 completers on one of two endpoints, with a mechanism that remains unexplained. Both
summaries describe the same paper; only the second is actionable by a funding agency or a regulator.

\section{Applying the framework to simulation}
\label{sec:apply}

 We therefore turn the same conditions on a methodology paper we published ourselves~\cite{abbracchio2026turning}, in which stratification was illustrated on a synthetic dataset whose variables correspond to those reported for the AMARANTH trial (NCT02245737) (n = 1,273; 740 placebo, 533 lanabecestat 20 mg). The dataset contains no real patient data. We obtained it in January 2026 but did not generate it; we have not been able to re-identify its source, and its generative parameters are unknown to us (the file, as analysed, is deposited at https://doi.org/10.5281/zenodo.22072407).

\paragraph{The descent} While the methodology discussed in the paper uses LLM-based clustering (a bottom rung technique), in the simulation, no LLM produced the data representation: categorical features were one-hot encoded, standardized, and reduced by principal component analysis to ten dimensions, in which $k$-means with $k=4$ were applied. Therefore, the descent was to the \emph{middle} rung, not the bottom. An LLM entered only afterward to generate prose descriptions of the
clusters, that is, to supply the \emph{why}. An unconstrained model
should not perform that step: doing so is \emph{self-surrogation} (Section~6).
The same model, constrained to retrieve published measurements that the
discovered stratum variables predict, can instead emit a protocol. We
separate the two uses below.

\paragraph{The strata are two demographic variables.} The clusters against the dataset can be reproduced exactly by a filter on two categorical fields. Cluster~0 (``Female-Dominant Mild-to-Moderate
Progressors'', $n=645$) consists of non-Hispanic women; Cluster~3 (``Male-Dominant Mild
Progressors'', $n=509$) the non-Hispanic men; Cluster~2 (``Hispanic Mixed-Sex Moderate Progressors'', $n=119$) the Hispanic participants. The three exhaust the dataset, which
also shows that the reported fourth cluster of one participant is a counting artifact.
\emph{Per se}, this outcome is unsurprising: one-hot encoding two high-variance categorical variables and partitioning the resulting geometry will recover those variables. In our simulation, the latent space returned a stratification expressible as a simple query, but the self-surrogates generated by the LLM attributed it to ``gender-specific factors like
hormonal history or comorbidities'' — factors that the dataset does not contain, as the LLM-generated text parenthetically concedes. What the
simulation lacked was an instrument that turns the concession into a
citation-backed assay rather than a claim.

\paragraph{Surrogates check} The significance tests, confidence intervals, and treatment-by-stratum interaction (not reported in \cite{abbracchio2026turning}) allow us to reach three conclusions
(Table~\ref{tab:strata}): the benefit in Cluster~0 survives ($p=0.0033$ on CDR-SB), the worsening in Cluster~2 does not ($p=0.057$), and the Cluster~3 difference,
correctly read as null, was never tested ($p=0.126$). 
So, the analysis we conducted on Vaghari et al. in Section~3 also applies to our simulation: a stratified surrogate supported by differences in means, with no interaction test, is not a direct claim about the heterogeneity of treatment effects.

\begin{figure}[t]
\centering
\includegraphics[width=\textwidth]{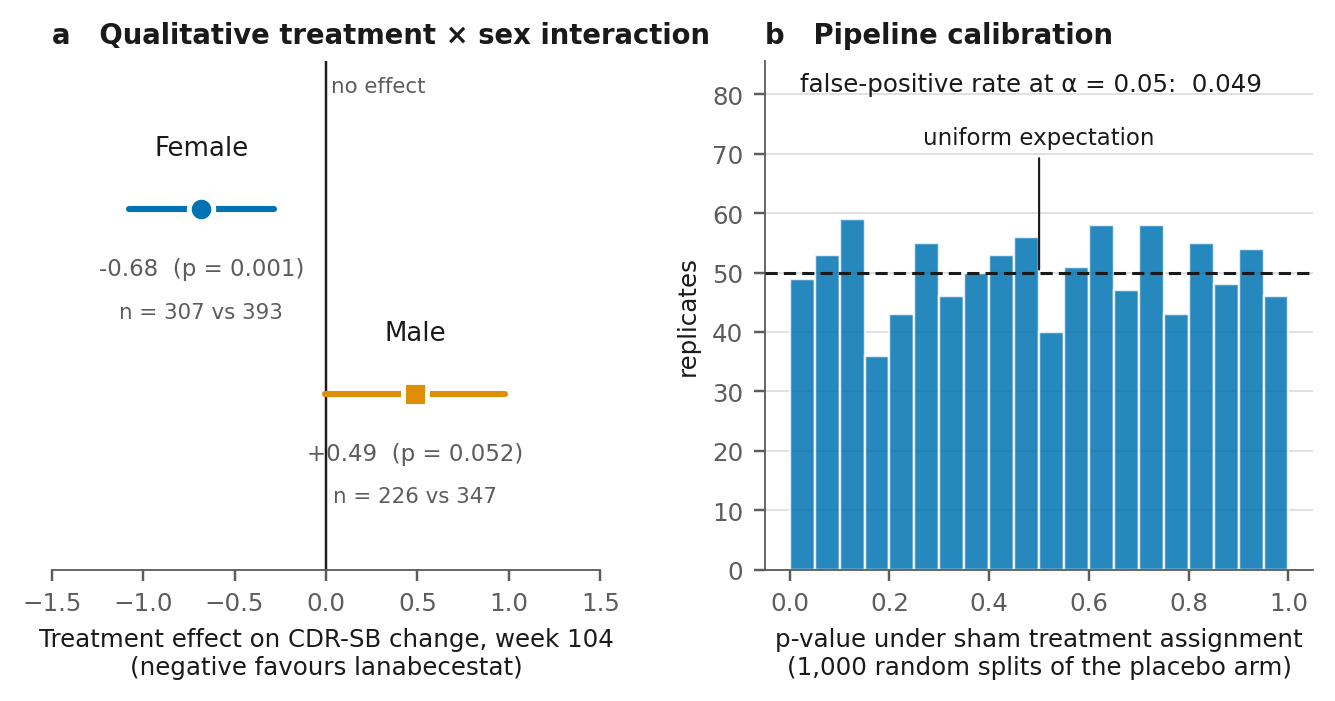}
\caption{Ascent diagnostics on simulated data. \textbf{a}, The recovered stratum effect
is a qualitative treatment-by-sex interaction: benefit in women, a harm-direction signal
in men. Points are mean differences with 95\% confidence intervals. \textbf{b},
Sham-treatment calibration. Re-running the full discovery procedure on 1,000 random
splits of the placebo arm yields a near-uniform p-value distribution and a false-positive
rate of 0.049, indicating that the pipeline does not generate spurious strata. Neither
diagnostic is available from a single real trial.}
\label{fig:sim}
\end{figure}

Tested across the whole dataset, the structure is a genuine qualitative interaction by
sex --- $-0.68$ in women ($p=0.0008$) against $+0.49$ in men ($p=0.052$), the latter in
the direction of harm (Fig.~\ref{fig:sim}a) --- with a covariate-adjusted interaction of
$-1.195$ ($p=0.00034$). The overall analysis is null, as intended ($\Delta$CDR-SB
$=-0.180$, $p=0.257$; $\Delta$ADAS-Cog13 $=-1.221$, $p=0.154$).

\paragraph{Checks a real trial cannot supply.} A sweep over 60 arbitrary stratum definitions returns 32 significant results, whose signs split cleanly by sex rather than
scattering, distinguishing structure from selection. We performed a sham-treatment control; 1,000 random re-splits of the placebo arm, re-running the whole discovery procedure, return a false-positive rate of 0.049 against a nominal 0.05 (Fig.~\ref{fig:sim}b): the
procedure does not manufacture strata where none exist. Only a simulation can establish that.

\paragraph{Discordance} The simulated interaction favors women. The
literature on sex differences in Alzheimer's disease is unsettled~\cite{beam2018,mielke2018},
but the largest recent anti-amyloid readout runs the other way, with CLARITY-AD reporting greater slowing in men~\cite{vandyck2023}. A simulated effect pointing against the available real-world evidence is a reminder that a simulation provides a test of a procedure, not a source of clinical direction.

\paragraph{One negative result} Attribution over a model that
\emph{used} treatment and its interactions assigned a mean $|$SHAP$|$ of 0.0006 to treatment alone, compared to 0.147 for the treatment-by-sex term, correctly locating the effect
in the interaction. But an otherwise identical model trained \emph{without} the treatment
variable produced a confident, well-ordered ranking containing no information about treatment at all—it recovered prognosis, and nothing in the output announced the substitution. This highlights the general hazard of using post-hoc explanations as surrogates: an
attribution layer returns a ranking, whether or not the model beneath it can represent the quantity of interest. Faithfulness to the model is not the same as relevance to the
question, and only the former is what such methods measure.

\paragraph{Comparison outcome} Scored under the same conditions, the two studies fail in complementary ways (Table~\ref{tab:compare}). Simulation provides the calibration and
robustness evidence that no single trial can, but it fails on provenance and external validity.
The re-analysis has provenance and external validity, but cannot supply a null control. The failures are not interchangeable: a simulation cannot support a clinical claim, and a
trial re-analysis cannot establish that its own discovery procedure is calibrated. A program aiming at the top rung needs both.

\begin{table}[t]
\centering
\small
\caption{Cluster-level claims~\cite{abbracchio2026turning},
with  significance tests. Each cluster is reproduced
exactly by a filter on two categorical fields.}
\label{tab:strata}
\begin{tabular}{@{}p{2.6cm}p{2.5cm}p{3.0cm}p{2.3cm}p{2.6cm}@{}}
\toprule
\textbf{Cluster} & \textbf{Equivalent filter} & \textbf{Reported means (pla vs act)} &
\textbf{Reported reading} & \textbf{Test} \\
\midrule
0 ($n=645$) & non-Hispanic women & CDR-SB 3.22 vs 2.62 & Benefit &
$p=0.0033$ --- holds \\
2 ($n=119$) & Hispanic participants & ADAS 7.3 vs 12.7 & Worse; possible non-responder &
$p=0.057$ --- \textbf{not significant} \\
3 ($n=509$) & non-Hispanic men & CDR-SB 3.19 vs 3.60 & No difference &
$p=0.126$ --- null, untested \\
\bottomrule
\end{tabular}
\end{table}

\begin{table}[t]
\centering
\small
\caption{The conditions applied to both studies.}
\label{tab:compare}
\begin{tabular}{@{}p{3.2cm}p{4.3cm}p{4.8cm}@{}}
\toprule
\textbf{Condition} & \textbf{Our simulation~\cite{abbracchio2026turning}} &
\textbf{Vaghari et al.~\cite{vaghari2025}} \\
\midrule
Provenance & \textbf{Not met} --- generative parameters of the synthetic dataset not pre-specified - artifact deposited at \[10.5281/zenodo.22072407\] & Met --- model, features, cohort and ensemble procedure specified;
notebooks deposited under CC~BY \\
External validation & \textbf{Not met} --- no real cohort & Partial --- independent ADNI
test ($n=419$) and out-of-sample AMARANTH; no DAYBREAK-ALZ replication \\
Traceability & \textbf{Not met as published} --- strata reported as semantic clusters
were two categorical variables & Met --- intrinsic, via the GMLVQ metric tensor rather
than an added explanation layer \\
Uncertainty quantification & \textbf{Met} (here) --- sham calibration at 0.049; not
reported originally & Partial --- effect sizes reported; week-104 attrition uncertainty
not propagated \\
Robustness to analytic choices & \textbf{Met} (here) --- 60-definition stratum sweep &
Not reported --- single stratification, no interaction test \\
Human oversight with veto & Not applicable & Met --- stratification clinically inspectable, anchored to a diagnostic gradient \\
Link to a falsifiable claim & Partial --- refutable about the pipeline, not the drug &
Met --- prospective design at 82 per arm \\
\midrule
\textbf{Ascent achieved} & \multicolumn{2}{p{9.4cm}}{\textbf{Neither reaches the top
rung. The simulation shows the procedure is calibrated; the re-analysis shows it finds
something real. Only together do they approach a warranted clinical claim.}} \\
\bottomrule
\end{tabular}
\end{table}

\subsection{From self-surrogation to literature-grounded hypotheses}
\label{sec:literature-grounding}

The failure diagnosed above is specific. It is not that an LLM touched
the analysis. It is that the model was asked to supply a mechanism after
a partition that two categorical fields had already exhausted. That is
\emph{self-surrogation}: a fluent sentence is treated as if it validated the
grouping. The methodology paper whose simulation we re-scored already
distinguished a different role for the same class of model --- a
semantics-aware latent space informed by biomedical text
\cite{abbracchio2026turning} --- which the simulation as executed did not
instantiate. The two roles should not be scored as one.

Once a machine-discovered stratum has been reduced to its simplest
description in the input variables --- here, non-Hispanic women versus
non-Hispanic men versus Hispanic participants --- the model can be
forbidden from inventing covariates and required to retrieve published
measurements that those variables predict. The question is no longer
``why does this cluster exist?'' but ``which quantities, absent from
this file but reported for demographically matched cohorts, would be
expected to differ in this stratum, and can be assayed next?''
Circulating estradiol and estrogen-metabolite profiles differ by
ethnicity in postmenopausal women \cite{wacker2009,kim2012}; the
estrogen--Alzheimer literature, while unsettled, already names the
measurements a protocol can make --- serum E2, SHBG, FSH
\cite{rahman2019,mielke2018}. None of these papers measures hormones in
AMARANTH or in our synthetic file. Citing them does not insert a hormone
column into Table~\ref{tab:strata}. What it produces is a risky
prediction for a new experiment: if the Cluster-0 benefit is
hormone-mediated, a treatment-by-estradiol interaction should appear in
demographically matched sera; if it does not, that reading is out.

That prediction has lower epistemic value than an inference on a dataset
in which hormone levels were recorded. Analogical distance is part of
the uncertainty. A study of postmenopausal estrogen metabolites is
already a step away from a 72-year-old Alzheimer cohort; a paper
estimating hormone levels in young women by ethnicity is a further
step, and the distance is a reason to veto the citation as a mechanism,
not a reason to suppress it as a hint. A procedure that retrieves only
the papers that flatter a pre-existing heuristic --- women, hormones,
Alzheimer --- while omitting the discordant readout that the largest
recent anti-amyloid trial favored men \cite{vandyck2023} is
self-surrogation with footnotes. The repair is therefore not ``add
citations.'' It is to treat retrieval as an instrument that must itself
satisfy the conditions of Section~\ref{sec:conditions}: the corpus,
query, prompt and seed are deposited; competing accounts are retrieved,
not a single story; a human veto checks that the cited population
matches the stratum in age, sex, ancestry and disease stage; and the
only sentence allowed to leave the procedure is one that names a
measurement and what would refute it.

Literature can also be placed \emph{before} clustering. Peer-reviewed
phenotypic equivalences may deform the geometry in which patients are
embedded --- APOE~$\varepsilon$4 and a TREM2 or microglial-pathway
variant are not the same genotype, but the record includes overlapping
progression phenotypes, an equivalence that is not a field in the
AMARANTH protocol. Traditional clustering then runs on that informed
space and remains interrogable. The LLM does not validate the clusters
and does not write their mechanism. It prepares a geometry; the ascent,
if it occurs, occurs in the laboratory. Ablating the literature term
(clustering with and without it) is the corresponding robustness check.

Scored against Table~\ref{tab:compare}, neither repair moves the
simulation to the top rung, and neither substitutes for Vaghari et
al.'s real cohort. What they change is the last row of the simulation
column: the link to a falsifiable claim becomes a specified assay
rather than a claim about a pipeline alone. That is the difference
between an LLM that explains a cluster and an LLM that proposes an
experiment. The former is the error Section~\ref{sec:action} names.
The latter is a planned step off the bottom rung, and only the
experiment climbs.

A practical instrument realizing the constrained retrieval described above is a staged knowledge-graph pipeline that itself must satisfy the conditions of Section~\ref{sec:conditions}. Structured queries are submitted to PubMed via NCBI E-utilities; a MedCPT bi-encoder re-ranks abstracts so that only the top-\(K\) reach the model. Entity resolution at temperature zero produces inspectable alias-to-canonical mappings. Extraction of phenotypic equivalences (generic or conditional) is forced into a strict JSON schema that mandates a verbatim quote, PMID, effect direction and confidence; these become parallel edges in a NetworkX MultiDiGraph, preserving distinct evidence rather than collapsing it. Node2Vec embeddings followed by silhouette-selected clustering surface candidate measurements or regimes. Because every edge carries source provenance, the graph is auditable. Competing accounts are retained as first-class parallel edges. Query strategy, retmax, top-\(K\), prompts and seeds are deposited. Open-world questions remain first-class: where to look next (query and top-\(K\) choices are lower-rung inferences), when to stop (each probe consumes statistical power), what to keep (rejected and under-powered hypotheses must remain nodes), and what was never visited (coverage of the literature is itself a claim with uncertainty). The graph prepares geometry or names assays; ascent still requires the laboratory experiment.

\section{Extending the ladder to therapy choice: Risk-Adjusted Benefit}
\label{sec:rab}

The Epistemological Ladder is not limited to re-analysis of a single terminated trial. In therapy choice under heterogeneous response and harm, risk-adjusted measures of benefit are required. Analogous to the Sharpe ratio in finance, \(\mathrm{SR}=(r-r_f)/\sigma\), we propose a Risk-Adjusted Benefit (RAB) as a construct in the spirit of existing quantitative benefit-risk (qBRA) ratios:
\begin{equation}
\mathrm{RAB}=\frac{\mathbb{E}[\text{clinical benefit}]-\text{baseline or MCID}}{\sigma_{\text{outcome}}},
\end{equation}
where the denominator captures response variability or an estimate of harm risk. Higher RAB indicates better excess benefit per unit of outcome variability and can rank candidate interventions, support enrichment strategies, or inform personalised selection. Variants (for example Sortino-style downside measures) exist in the health-economics literature; the point is the epistemic discipline, not a particular formula.

Descent for exploration builds a literature knowledge graph of assessment regimes (6-month, 12-month, continuous digital monitoring), outcome processes (AR(1) progression, measurement noise, calendar effects), and their effects on bias or precision, using the same controlled pipeline of retrieval, temperature-zero extraction with mandatory verbatim quotes and PMIDs, and MultiDiGraph construction. Node2Vec embeddings and clustering surface candidate frequencies. This graph is itself a lower-rung instrument: the choice of query and top-\(K\) decides what can ever be contained, and coverage of the open literature is a claim with its own uncertainty.

Assessment frequency is not neutral. Positive serial correlation in disease progression inflates naïve annualised-style RAB under simple aggregation---the same phenomenon documented by Lo for Sharpe ratios under AR(1) processes~\cite{lo2002}. Measurement noise at high frequency, irregular visit schedules, and post-hoc selection of the most favourable window constitute a garden-of-forking-paths problem that agentic pipelines can traverse at machine speed.

Ascent therefore forbids asking the model ``why this interval?'' and requires an explicit, testable claim, for example:
\begin{quote}
A 6-month cognitive assessment interval yields a lower mean-squared error for the annualised RAB estimator than a 12-month interval when patient progression exhibits mild AR(1) serial correlation of magnitude \(\rho\approx 0.15\).
\end{quote}
The claim specifies what would refute it. Verification is by Monte Carlo under controlled progression processes or by bootstrap on real longitudinal series. If unsupported, the claim is rejected and the knowledge graph is updated. The same failure modes apply---self-surrogation of a fluent frequency description, or attribution substitution that returns a ranking whether or not the model represents the frequency effect on RAB. The remedy is reduction to the simplest description in the input variables, followed by the symbolic claim under a logged human veto. Properly constrained agents (literature-retrieval, robustness, and design agents) can multiply the capacity to generate such higher-rung candidate claims, but only the verification climbs the ladder. Neither the RAB definition nor any particular frequency claim reaches the top rung; both become instruments that generate refutable experiments.

\section{Conditions for ascent}
\label{sec:conditions}

No inference derived from a lower rung should be accepted as input to a higher-rung claim unless it satisfies: \emph{provenance} sufficient to reproduce it, including prompt strategy and seed for generative models; \emph{external validation}, with degradation
beyond a pre-specified threshold treated as falsification; \emph{traceability} of human-interpretable inputs; \emph{uncertainty} propagated to the analyzed rather than the
recruited sample; \emph{robustness} to the analytic choices that defined the stratum;
\emph{human veto}, logged; and a \emph{traceable link to a falsifiable claim}.

The third condition deserves caution because it constrains the program we advocate for ourselves.
Post-hoc attribution is not a general-purpose ladder climbing method: Shapley values have known
pathologies as feature-importance measures~\cite{kumar2020}, and impossibility results show that broad classes of attribution methods cannot be guaranteed to beat random guessing
on certain inference tasks~\cite{bilodeau2024}. This is why the Vaghari case is instructive—traceability was intrinsic to the metric-learning formulation—and why
our simulation is instructive in the opposite direction: an added explanation layer described strata
in terms that the data could not support and did so fluently. Where post-hoc methods are
unavoidable, symbolic approximation such as MFE~\cite{apolloni2020} at least yields an
explicit functional form whose residuals can be tested and whose degree can be falsified.
We are evaluating MFE against intrinsic metric-learning stratification on this trial family; we report the framework here independently of that outcome.

\section{Call to action}
\label{sec:action}

Interpretive biomedical disciplines are unusually exposed. They cannot always ascend to
purely theory-driven reasoning because scale and complexity forbid it; yet sustained
residence on the lower rungs erodes the critical analysis that defines scholarship and
does so silently. We therefore propose five concrete measures.

\textbf{Declare the rung.} Papers reporting AI-assisted inference in clinical research
should state, in the abstract, which rung the central claim occupies and what would be
required to raise it. This costs one sentence and would have made the distinctions drawn
above routine rather than effortful.

\textbf{Report the analyzed sample, not the cohort.} Where a stratified claim rests on a
fraction of the enrolled population, that fraction belongs in the abstract. This is an old
standard that AI-enabled subgroup discovery makes newly urgent, because such methods
multiply the number of strata in which a small completer sample can be found.

\textbf{Characterize the discovered strata in the input variables.} A machine-discovered
subgroup should be reported alongside the simplest description that the input data permits.
Where that turns out to be values of the recorded features, as in our own study, the reader is entitled to know before being offered a mechanism.

\textbf{Prefer intrinsic interpretability and never let a claim surrogate for itself.}
Where descent is necessary, ascent should be planned at design time rather than improvised
at analysis time. The failure mode to avoid is \emph{self-surrogation} — treating the
model's own assertion as the thing that validates it. Two routes escape it. A machine-defined stratum can be written directly into the entry criteria of a new study,
so the assertion becomes a prospective endpoint; this is slow and carries the highest
epistemic gain. Or it can be tied to measurable biology: if the stratum is enriched for a
qualified biomarker, that biomarker becomes the endpoint and can be tested in banked
samples. This is faster and yields less, but it is a real ascent available now. 
A literature-constrained retrieval step is a third route, weaker than
both: it does not make the missing variable present, but it can name
the assay that would (Section~\ref{sec:literature-grounding}). That route is an instrument of ascent, not an ascent completed.
Where post-hoc explanation is unavoidable, its faithfulness should be measured
(Table~\ref{tab:metrics}) and reported as a result rather than assumed.

\textbf{Extend the reporting standards.} CONSORT-AI and SPIRIT-AI govern trials in which
AI is the \emph{intervention}~\cite{liu2020}. No equivalent covers AI used in post-hoc
analysis of trials that have already reported—the setting of every study discussed
here, and a fast-growing one. We propose a short supplementary declaration for such re-analyses, with four sections: (1) Experiment overview, stating the enrolled cohort size next to the analysed completer sample; (2) Epistemological declaration, stating which rung the central claim occupies and what would be required to raise it; (3) Method and rationale of the ascent, describing each step together with its verification check; and (4) Certification and supervision, naming the human veto with authority to reject and stating the falsifiable link. Discovered strata should be characterised in the simplest description permitted by the input variables before any mechanism is proposed. The checklist is short and largely assembled from items these guidelines already contain. The form is a mock-up; the habit is the point.

The LLM era could democratize intellectual work while preserving human stewardship, but
only if the profession retains the habit of asking how far a claim has climbed. Human
oversight is not automatically a safeguard: reviewers are subject to automation bias and
are most likely to wave through a machine inference that flatters an existing professional
heuristic. We include ourselves in that warning; Section~4 is what it looked like to apply
our own criteria to our own work. A civilization is not the sum of its answers. It is the
sum of its reasons.

\begin{table}[t]
\centering
\small
\caption{Selected local epistemic-value metrics for assessing an ascent step.}
\label{tab:metrics}
\begin{tabular}{@{}p{3.4cm}p{7.2cm}p{2.6cm}@{}}
\toprule
\textbf{Metric} & \textbf{Description} & \textbf{Key reference} \\
\midrule
Faithfulness / fidelity & Whether the explanation reflects the model's decision process,
via feature ablation or perturbation tests & Yeh et al.~\cite{yeh2019} \\
Stability / robustness & Consistency of explanations under small input perturbations &
Nauta et al.~\cite{nauta2023} \\
Counterfactual stability & Whether the explanation survives ``what-if'' scenarios &
Verma et al.~\cite{verma2020} \\
Explicitness / comprehensibility & Simplicity of the surrogate: number of terms,
polynomial degree & Apolloni \& Damiani~\cite{apolloni2020} \\
Completeness & Extent to which the explanation covers the model's full logic &
Carvalho et al.~\cite{carvalho2019} \\
\bottomrule
\end{tabular}
\end{table}

\section*{Acknowledgements}

The authors are grateful to Dr. Mirella Mastretti, ALGORADAR, Italy, for inspiring our
reasoning on AI epistemic value. The authors are supported by the EU COST Action
``PRESTO''.

\section*{Competing interests}
The authors declare no competing interests.

\section*{Data availability}
The analyses in Section 4 were performed on a synthetic dataset (n = 1,273) whose variables correspond to those reported for the AMARANTH trial (NCT02245737). It contains no real patient data. The dataset was obtained by the authors in January 2026; we did not generate it, so its generative parameters are unknown. The file, as analysed, is deposited at https://doi.org/10.5281/zenodo.22072407; the final record in the archived file is truncated, which does not affect any reported analysis. Registry metadata for NCT02245737 was downloaded from ClinicalTrials.gov. The re-analysis in Section 3 uses summary statistics reported by Vaghari et al. (2025) and their associated public deposit; no individual-level trial data were accessed by us. Code for the sham-treatment calibration and stratum sweep (Figs. 3a–b) is available from the corresponding author on request.

\end{document}